\documentclass{article}

\usepackage{microtype}
\usepackage{graphicx}
\usepackage{subcaption}
\usepackage{booktabs}

\usepackage{hyperref}
\usepackage{enumitem}

\usepackage{amsmath}
\usepackage{amssymb}
\usepackage{algorithm}
\usepackage{algorithmic}
\usepackage{multirow}
\usepackage{xcolor}
\usepackage{colortbl}

\RequirePackage{xspace}
\makeatletter
\DeclareRobustCommand\onedot{\futurelet\@let@token\@onedot}
\def\@onedot{\ifx\@let@token.\else.\null\fi\xspace}
\def\ie{\emph{i.e}\onedot}
\makeatother

\AtBeginDocument{
    \setlength{\abovedisplayskip}{3pt plus 1pt minus 1pt}
    \setlength{\belowdisplayskip}{3pt plus 1pt minus 1pt}
    \setlength{\abovedisplayshortskip}{2pt plus 1pt}
    \setlength{\belowdisplayshortskip}{3pt plus 1pt minus 1pt}
}

\usepackage[preprint]{icml2027}

\usepackage{mathtools}

\usepackage[capitalize,noabbrev]{cleveref}

\icmltitlerunning{Reelvolve: Recursively Self-Evolving Code-Video Agents}
\input{reelvolve-authors}
\begin{document}

\twocolumn[
  \icmltitle{Reelvolve: Recursively Self-Evolving Code-Video Agents}

  \icmlsetsymbol{equal}{*}

  \begin{icmlauthorlist}
    \icmlauthor{Merrick Lei}{tencent}
    \icmlauthor{Yujia Zhang}{tencent}
    \icmlauthor{Longbin Ji}{tencent}
    \icmlauthor{Kaifei Wang}{tencent}
    \icmlauthor{Xiaodi Li}{tencent}
    \icmlauthor{Le Wang}{tencent}
    \icmlauthor{Quande Liu}{tencent}
    \icmlauthor{Xi Chen}{tencent}
    \end{icmlauthorlist}

    \icmlaffiliation{tencent}{Online Video BU, Tencent}


  \vskip 0.3in
{\centering\includegraphics[width=\linewidth]{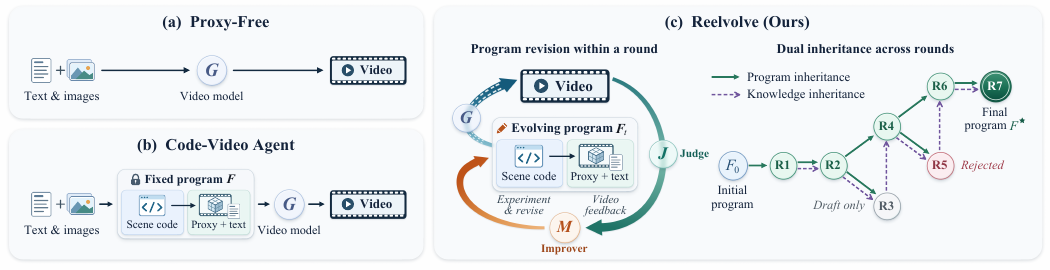}
\vspace{-14pt}
\captionof{figure}{
\textbf{Comparison of our Reelvolve with existing video generation paradigms.}
\textbf{(a)} Proxy-free methods generate videos directly from text and images.
\textbf{(b)} Conventional code-video agents follow a fixed production program to construct scenes and render proxy videos.
\textbf{(c)} Reelvolve evolves the production program itself through autonomous experiments guided by video feedback, continually refining the division of control between code and the video model.
Across rounds, Reelvolve inherits validated program revisions and retains knowledge from every exploration.
}
\label{fig:teaser}\par}
\vspace{8pt}
]

\printAffiliationsAndNotice{}

\begin{abstract}
Code-video agents use 3D programs to stage scenes and render proxy videos that guide video foundation models.
However, collaboration between code and video models still faces the dual challenges of under-following and over-following. The generated video may deviate from the interaction timing specified in code while faithfully reproducing the proxy video's crude appearance.
This makes it difficult to handcraft a general strategy for deciding what code should explicitly control, to what extent, and how to convey these constraints to the video model.
Thus, we propose \textbf{Reelvolve}, a framework for recursively self-evolving code-video agents.
Reelvolve extends the role of code from expressing creative intent for individual scenes to supporting controlled experiments on video generation and encoding evolvable production strategies shared across tasks. This allows the division of control between code and the video model to evolve with experience. Within a hierarchical program evolution space, the agent uses evidence from its own experiments to choose the granularity of its revisions. It can refine behavioral instructions, develop reusable tools, or restructure workflows to jointly improve scene construction and video conditioning. Through dual inheritance of programs and knowledge, Reelvolve preserves both validated production capabilities and insights gained during exploration.
We further introduce CVRSI-Bench to evaluate recursive self-improvement in code-video agents.
Experiments show that Reelvolve improves both spatiotemporal control and video quality through evolution. Its overall score exceeds that of the initial agent by 7.1\% with MiniMax H3 and 6.0\% with Seedance 2.5.

\end{abstract}

\vspace{-18pt}
\section{Introduction}

Recent advances in video foundation models have enabled the generation of visually compelling videos with rich content from textual descriptions or reference images alone~\citep{wan2025,seedance}.
However, achieving precise spatiotemporal control from these inputs alone remains challenging, particularly for creative tasks involving multi-subject interactions~\citep{t2vcompbench}, complex camera movements~\citep{cameractrl}, and sequences of events~\citep{mindthetime}.
To address this challenge, code-video agents such as VideoCoCo~\citep{videococo}, Code World Model~\citep{cwm}, and Code Video Model~\citep{cvm} write and execute 3D scene programs that explicitly specify scene layouts, subject motion, and camera trajectories.
The agents render these scenes into proxy videos that provide fine-grained spatiotemporal guidance to video foundation models.
By combining the precise control afforded by programmatic modeling with the rich generative priors of video foundation models, this paradigm offers a promising approach to controllable video generation in complex scenarios.

However, this paradigm introduces a fundamental representational tension.
A proxy video often depicts far more than the creator intends to constrain.
To convey specific spatiotemporal relationships, the agent must also make concrete choices about object geometry, surface materials, and motion details.
Once rendered, the intended constraints and incidental modeling approximations become difficult for the video model to distinguish.
This gives rise to two failure modes.
In \textbf{under-following}, the generated video deviates from the trajectories, interactions, or event timing specified in code~\citep{prowbench,proxygenbench}.
In \textbf{over-following}, it faithfully reproduces the proxy's coarse geometry, rudimentary materials, and stiff motion~\citep{prowbench,cvm,proxygenbench}.

Consider a baton exchange in a relay race.
Specifying the runners' trajectories alone can determine when they meet but may leave the exact moment of the exchange ambiguous.
The very hand movements that clarify the timing of the exchange can also carry the stiffness of the simplified animation into the final video.
ProxyGenBench~\citep{proxygenbench} reports a similar trade-off, finding that more detailed proxies improve structural adherence but limit the video model's ability to fill in natural details.
While the agent can verify the timing of the exchange by executing the code, determining whether the video model preserves that timing without reproducing the stiffness requires actual video generation.
A single handcrafted production strategy is therefore unlikely to accommodate diverse tasks, visual styles, and video models~\citep{codadavinci}.
This raises the central question of our work:
\emph{Can an agent learn through autonomous experimentation what code should control, to what extent, and how to effectively convey this division of control to the video model?}

Recent advances in recursive self-improvement (RSI) offer a promising avenue for addressing the above mentioned question~\citep{fan2026harness}.
However, realizing this goal in code-video agents presents three interrelated challenges.
\textbf{(1) Discover.} How can an agent determine the effect of a specific production decision on the final video?
General-purpose RSI frameworks typically leverage execution traces and evaluation feedback to diagnose problems and guide improvements~\citep{gepa,adas,dgm,metaharness}.
In code-video generation, however, rerunning the entire production workflow entangles the effects of scene code, proxy appearance, textual conditioning, and generation randomness, making it difficult to isolate the effect of a single change.
\textbf{(2) Coordinate.} How can an agent coordinate the division of control between code and the video model?
Existing work on RSI for video generation primarily focuses on evolving directorial strategies through textual instructions~\citep{cineevolve,cineforge} or improving 3D scene programming through scene-level 4D verification~\citep{videorsi}.
However, textual instructions alone often struggle to override the visual cues embedded in proxy videos, and optimizing scene construction or video conditioning in isolation may even degrade overall performance due to incompatibilities between stages.
\textbf{(3) Accumulate.} How can an agent translate findings from individual experiments into reusable capabilities across tasks and rounds of evolution?
A revision that improves performance on one task or evaluation dimension may lead to regressions on others.
Yet a greedy evolutionary process that retains only the winning program in each round discards valuable insights gained from revisions that were not adopted.

To address these challenges, we propose \textbf{Reelvolve}, a framework for recursively self-evolving code-video agents, as illustrated in Figure~\ref{fig:teaser}.
In Reelvolve, code serves three roles.
It expresses creative intent for individual scenes, enables controlled experiments on video generation, and encodes production strategies that are shared across tasks and continually evolve.
Specifically, to discover how individual production decisions affect the final video, the improver examines past production traces and video feedback.
Through trace replay, it can reuse intermediate states or selectively modify individual conditioning inputs to isolate the effect of a single change from other factors.
To coordinate the division of control between code and the video model, Reelvolve constructs a hierarchical program evolution space.
The agent autonomously chooses the granularity of its revisions based on the nature of the problems it identifies.
It can refine individual behavioral instructions, develop reusable tools and code libraries, or even restructure the entire production workflow and the coordination between stages.
To accumulate production capabilities that can be reused across tasks and continually refined, Reelvolve introduces dual inheritance of programs and knowledge.
Through multidimensional evaluation of spatiotemporal control and video quality, programs that demonstrate superior performance across tasks become the starting point for subsequent rounds of evolution.
Meanwhile, hypotheses, experimental evidence, and analytical tools accumulated during exploration are retained across all rounds.
Even when a round of exploration fails to produce a better program, the insights gained can still guide subsequent exploration.

To systematically evaluate recursive self-improvement in code-video agents, we introduce CVRSI-Bench.
Experiments demonstrate that, starting from a simple initial production program, Reelvolve improves both spatiotemporal control and video quality through self-evolution, outperforming code-video agent baselines with handcrafted production strategies.
Drawing on our practical experience in building and evolving Reelvolve, we further distill four design principles for recursive self-improvement in code-video agents, covering cross-stage coupling, the evolution space, empirical exploration, and evaluation feedback.

Our main contributions are summarized as follows.

\begin{itemize}[leftmargin=*,nosep]
    \item We propose \textbf{Reelvolve}, the first framework to explore cross-stage co-evolution throughout the production workflow of code-video agents.
    By representing production strategies shared across tasks as evolvable programs, Reelvolve allows the division of control between code and the video model to evolve with experience.

    \item We design an autonomous experimentation mechanism based on trace replay and a hierarchical program evolution space, enabling agents to choose the granularity of their revisions based on experimental evidence and jointly refine scene construction and video conditioning.
    We further introduce dual inheritance of programs and knowledge to preserve both validated production capabilities and insights gained during exploration.

    \item We introduce CVRSI-Bench to systematically evaluate recursive self-improvement in code-video agents.
    Experiments demonstrate that Reelvolve improves both spatiotemporal control capability and video quality through multi-round evolution.

    \item Drawing on our experience in building and evolving Reelvolve, we distill four design principles for recursive self-improvement in code-video agents, offering guidance for the design of self-evolving agent frameworks.
\end{itemize}
\section{Related Work}

\subsection{Code-Video Agents}

Code-video agents offer a new approach to controllable video generation by coordinating subject motion, physical interactions, and camera trajectories through executable scene programs.
VideoCoCo~\citep{videococo} employs Blender simulations to produce spatiotemporal drafts that guide video synthesis, while Code World Model~\citep{cwm} maintains a persistent world state through code and renders its evolution into proxy videos.
To coordinate programmatic modeling with the generative capabilities of video models, Code Video Model~\citep{cvm} restricts proxy conditioning to the early stages of diffusion sampling, preserving scene structure while mitigating the transfer of simplified appearance to the final video.
CodeV~\citep{codev} further combines hierarchical agent orchestration with cross-granularity proxy training to improve complex scene modeling and enhance the adaptability of video models to proxies with varying detail levels.

Recent studies have begun to explore the division of control between code and video models.
Coda-DaVinci~\citep{codadavinci} derives entity-specific modeling and generation strategies from systematic experiments, for instance, by specifying overall human motion in code while leaving finer movements to the video model.
ProxyGenBench~\citep{proxygenbench} and PrevisWorld~\citep{previsworld} further show that controllability depends on proxy fidelity, compatibility among conditioning inputs, and the generative characteristics of individual video models.
These findings highlight the difficulty of prescribing a fixed division of control through handcrafted production strategies, even for entities of the same type.
Reelvolve extends this line of research by enabling agents to autonomously investigate the effects of different production decisions through controlled experiments and continually evolve their production strategies across tasks.

\begin{figure*}[t]
    \centering
    \includegraphics[width=\textwidth]{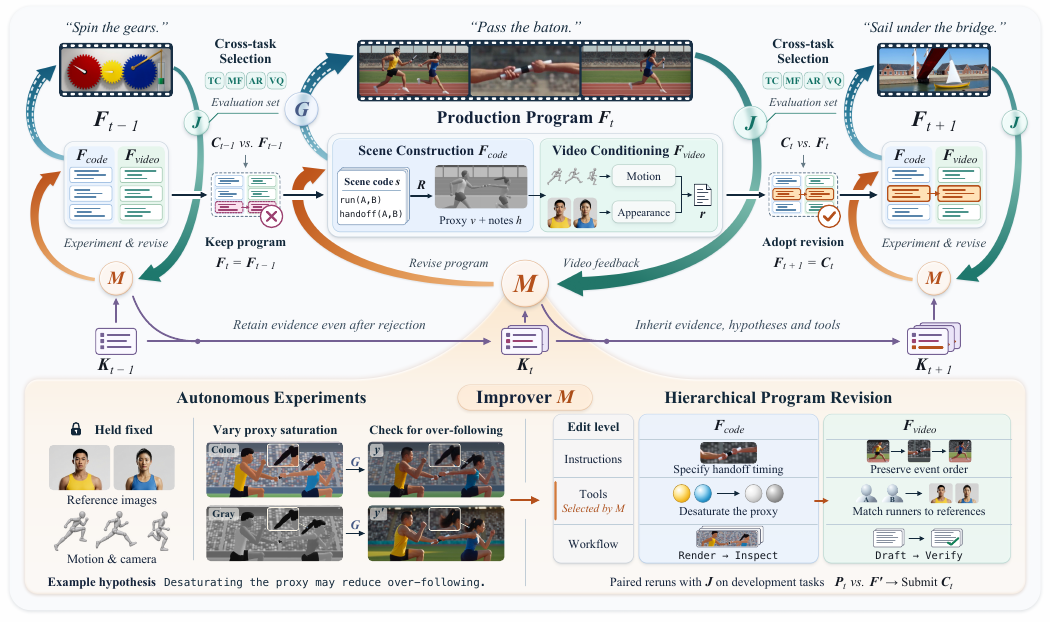}
    \vspace{-16pt}
   \caption{Overview of the proposed Reelvolve.
\textbf{Top:} At each round, the improver $M$ leverages video feedback from the judge $J$ and accumulated knowledge $K_t$ to revise the production program $F_t$.
Cross-task selection determines whether the candidate $C_t$ replaces the incumbent, while knowledge accumulated during exploration is inherited regardless of the selection outcome.
\textbf{Bottom:} The improver autonomously conducts controlled experiments and uses the resulting evidence to choose the granularity of program revisions across instructions, tools, and workflows.}
\label{fig:rv-framework}
\vspace{-14pt}
\end{figure*}

\subsection{Recursive Self-Improvement of Agents}

Recursive self-improvement (RSI) aims to enable agents to continually enhance their problem-solving capabilities through their own experience and feedback.
Prior work has explored agent improvement at various levels, ranging from refining behavioral instructions in GEPA~\citep{gepa} to optimizing entire agent programs and harnesses in ADAS~\citep{adas}, the Darwin G{\"o}del Machine~\citep{dgm}, and Meta-Harness~\citep{metaharness}.
Recently, RSI has also been introduced into video generation.
CineEvolve~\citep{cineevolve} jointly improves directing and critique through alternating reinforcement learning, while CineForge~\citep{cineforge} identifies recurring issues across production trajectories from different stories and continually refines stage-specific production strategies.
These approaches primarily focus on narrative planning, shot design, and production workflows for long-form video generation.

In code-driven video generation, existing efforts have primarily focused on improving individual components of the system.
Video-Coder~\citep{videocoder} trains coding agents with rewards for program execution and final video quality.
VideoRSI~\citep{videorsi} leverages 4D spatiotemporal verification to guide both model fine-tuning and workflow evolution for scene programming, while AuraWorld~\citep{auraworld} iteratively trains a dedicated video renderer for each world.
However, scene construction and video conditioning are tightly coupled in code-video agents.
Changes in what is modeled and how it is represented often require corresponding adjustments to generation instructions and reference conditions.
Optimizing individual stages in isolation may therefore overlook improvements that require coordinated changes across stages.
In this work, we introduce Reelvolve, which is the first framework to explore cross-stage co-evolution throughout the production workflow of code-video agents.
By incorporating scene construction, video conditioning, and the division of control between them into a unified program evolution space, Reelvolve enables agents to continually improve their video production capabilities as a whole.

\section{Methodology}
\label{sec:method}

\subsection{Method Overview}
\label{sec:rv-overview}

Reelvolve enables code-video agents to progressively refine the division of control between code and the video model through autonomous experimentation.
As illustrated in Figure~\ref{fig:rv-framework}, Reelvolve embodies the three roles of code within a unified loop: per-scene programs $s$ express creative intent, executable traces enable controlled experiments on video generation, and a shared production program $F$ encodes cross-task strategies that an improver $M$ recursively revises based on experimental evidence.

We represent a video creation task as $x=(p,\mathcal{I},T,\rho)$, where $p$ denotes the text prompt, $\mathcal{I}$ a sequence of reference images, $T$ the video duration, and $\rho$ the aspect ratio.
Given $x$, the production program $F=(F_{\mathrm{code}},F_{\mathrm{video}})$ performs scene construction and video conditioning in sequence.
Denoting the renderer by $R$ and the video foundation model by $G$, we formulate the video production process as
\begin{equation}
\label{eq:rv-production}
\begin{aligned}
(s,h)&=F_{\mathrm{code}}(x;R), & v&=R(s),\\
r&=F_{\mathrm{video}}(x,s,v,h), & y&\sim G(\cdot\mid r).
\end{aligned}
\end{equation}
Based on the creative requirements, $F_{\mathrm{code}}$ determines which objects, relations, and dynamic processes to explicitly model and writes a 3D scene program $s$.
It can invoke the renderer to preview keyframes, inspect the scene, and revise it as needed.
Alongside the proxy video $v$, the agent can provide scene notes $h$ that specify information such as the timing of key events and the correspondence between characters and reference images.
$F_{\mathrm{video}}$ combines the original task with these intermediate outputs to construct a generation request $r=(u,\mathcal{I}',\tilde{v},T,\rho)$.
Here, $\mathcal{I}'$ denotes the selected and ordered sequence of reference images; $\tilde{v}\in\{v,\varnothing\}$ indicates whether the proxy video is included.
The generation instructions $u$ specify how the video foundation model should use each conditioning input to produce the final video $y$.

By revising $F$, the agent can adjust what code explicitly controls, which details the video model supplies, and how these constraints are conveyed to the video model.
We formulate this process as a cross-task program optimization problem.
With the parameters of the foundation models fixed, our objective is to maximize the expected overall score across tasks,
\begin{equation}
\label{eq:rv-objective}
\max_{F\in\mathcal{F}}
\mathbb{E}_{x\sim\mathcal{P}}
\left[\mathbf{w}^{\top}\mathbf{q}_x(F)\right],
\end{equation}
where $\mathcal{F}$ denotes the space of production programs satisfying the interface and resource constraints, and $\mathcal{P}$ denotes the distribution of video creation tasks.
The vector $\mathbf{q}_x(F)$ contains the expected scores of $F$ on task $x$ across evaluation dimensions, and $\mathbf{w}$ specifies their predefined weights.

To achieve this objective, Reelvolve starts from an initial production program $F_0$ and employs a fixed multimodal agent capable of visual analysis, code editing, and tool use as the improver $M$.
At each round $t$, $M$ draws on accumulated knowledge $K_t$ and feedback on the generated videos from a judge $J$ to autonomously design and conduct controlled experiments.
Within a hierarchical program evolution space, $M$ uses the resulting evidence to choose the granularity of its revisions and jointly improve $F_{\mathrm{code}}$ and $F_{\mathrm{video}}$.

A candidate program $C_t$ replaces the incumbent program $F_t$ if it satisfies the selection criteria on the evaluation set.
Regardless of whether the candidate is accepted, Reelvolve retains the experimental evidence, hypotheses, and analysis tools accumulated during the round.
The resulting production program $F_{t+1}$ and updated knowledge $K_{t+1}$ together form the basis for the next round of exploration.

\subsection{Autonomous Experimentation via Trace Replay}
\label{sec:rv-replay}

By replaying production traces, the improver $M$ can compare how different production decisions affect the final video for the same task.

In each round $t$, we use the incumbent program $F_t$ as the parent program $P_t$ by default.
Alternatively, we may select a previously retained program that excels in a particular evaluation dimension.
We sample a set of tasks from the development set $\mathcal{S}_{\mathrm{dev}}$ and execute $P_t$ on each task, recording the production trace $\tau=(x,s,h,v,r,y)$, tool calls, and feedback from the judge $J$.
The improver $M$ compares temporally aligned frames of the proxy video and the generated video, and examines the scene code and generation request to formulate hypotheses.

To test these hypotheses, Reelvolve leverages the executability of the production program and the reusability of intermediate results to enable $M$ to autonomously conduct controlled experiments at different levels of granularity.
These experiments can examine the overall effects of different production strategies or isolate the effect of an individual conditioning input on the generated video.

\textbf{Choosing where to resume execution.}
Based on the hypothesis under investigation, $M$ determines which stage to resume execution from and which intermediate results to reuse.
To examine whether a key event is clearly visible, $M$ can execute $F_{\mathrm{code}}$ alone and inspect the rendered frames without invoking $G$.
To investigate different video conditioning strategies, $M$ can reuse $(s,h,v)$ and rerun only $F_{\mathrm{video}}$ and $G$.

\textbf{Intervening on the generation request.}
To further isolate the effect of a single input, $M$ can directly edit a saved generation request.
Specifically, $M$ applies a transformation $\phi$ to a selected subset of fields $\Omega$ while keeping the remaining fields $\bar{\Omega}$ unchanged.
The modified request $r'$ and the corresponding generated video $y'$ are given by
\begin{equation}
\label{eq:rv-intervention}
r'_{\Omega}=\phi(r_{\Omega}), \quad
r'_{\bar{\Omega}}=r_{\bar{\Omega}},\quad
y'\sim G(\cdot\mid r').
\end{equation}

Consider the baton exchange in Figure~\ref{fig:rv-framework}.
Although the runners' outfits match the reference images, the receiving runner's ponytail retains the blocky appearance of the simplified proxy.
This observation may lead $M$ to hypothesize that a colored proxy encourages the video model to over-follow its appearance.
To test this hypothesis, $M$ can reduce the saturation of the proxy video while keeping all other conditioning inputs fixed.
By comparing $y$ and $y'$, $M$ can examine whether desaturation mitigates over-following while preserving the intended motion trajectories and handoff timing.
To account for the stochasticity of video generation, $M$ may repeat the experiment or test the same hypothesis on other development tasks.

\subsection{Hierarchical Program Revision}
\label{sec:rv-revision}

Drawing on evidence from its own experiments, the improver $M$ autonomously revises the production program $F$ at different levels of granularity to jointly improve scene construction and video conditioning.
This allows the division of control between code and the video model to evolve with experience.

\textbf{Hierarchical Program Evolution Space.}
The same experimental finding can be translated into reusable production strategies through different forms of program revision.
To this end, Reelvolve constructs a hierarchical program evolution space in which each level corresponds to a distinct granularity of revision.
Guided by experimental evidence, the improver $M$ autonomously chooses the granularity of its revisions, ranging from refining the agent's decision-making strategies and extending its capabilities to restructuring its production workflow.

Specifically, at the level of \emph{behavioral instructions}, $M$ can revise the principles that guide the agent in modeling scenes, expressing dynamic relations, and organizing conditioning inputs.
At the level of \emph{tools and code libraries}, $M$ can develop or refine reusable program components to extend the agent's capabilities in scene construction, geometric computation, rendering, and automated verification.
At the \emph{workflow} level, $M$ can reorganize how tasks are decomposed and executed within each production stage.
This includes adjusting the division of responsibilities, execution order, tool allocation, and information flow across agent sessions, as well as introducing mechanisms for inspection and feedback-driven refinement.

$M$ can combine modifications across multiple levels within a single program revision.
Throughout evolution, the order of the two production stages, their external interfaces, and their resource budgets remain fixed.

\textbf{Cross-Stage Co-Evolution.}
Scene construction and video conditioning jointly determine how the agent conveys creative requirements to the video model.
When $F_{\mathrm{code}}$ changes the cues used to express a particular constraint in the proxy video or scene notes, $F_{\mathrm{video}}$ can accordingly adjust the generation instructions and the way reference images are used.
The improver $M$ incorporates these interdependent revisions into a single program to evaluate their joint effect on the generated video.

Returning to the baton exchange example, desaturating the proxy may mitigate over-following but also remove color cues that distinguish the two runners.
If the generation instructions still identify the runners by their jersey colors, the video model may struggle to associate each runner with the correct reference image.
To address this issue, $M$ can equip $F_{\mathrm{code}}$ with a rendering tool that selectively reduces the saturation of placeholder materials.
The revised $F_{\mathrm{code}}$ also records each runner's starting position, direction of motion, and corresponding reference image in the scene notes $h$.
In turn, $F_{\mathrm{video}}$ can distinguish the runners by their positions and directions of motion in the generation instructions and associate each with the appropriate appearance reference.

\textbf{End-to-End Execution and Paired Comparison.}
To examine whether the revised production program $F'$ can autonomously apply the new strategy without intervention from the improver, we rerun the entire video production workflow from the original task inputs.
The improver $M$ then performs a paired comparison between $F'$ and its parent program $P_t$ on the same development tasks, examining changes in both individual evaluation dimensions and the overall score.
By considering the generated videos and production traces for individual tasks alongside the accumulated experimental evidence, $M$ assesses whether the observed changes can be attributed to the program revisions.
It then autonomously decides whether to conduct further experiments, continue revising the program, or submit a candidate $C_t$.

\subsection{Multidimensional Feedback for Program Evolution}
\label{sec:rv-selection}

Reelvolve evaluates the final videos to assess the agent's production capabilities and test whether program revisions improve performance across tasks.

\textbf{Multidimensional Video Judge.}
Code-video agents must preserve creative intent while drawing on the video model's generative capabilities.
Stronger proxy guidance can improve adherence to spatiotemporal constraints but may also transfer stiff motion and crude appearance from simplified models to the final video.
To capture these effects, we use a multimodal model as the judge $J$ to assess four complementary dimensions.

\emph{Task and Control Compliance (TC)} measures physical plausibility and adherence to individual requirements for subject motion, spatial relations, interaction timing, and camera trajectories.
\emph{Motion Fidelity (MF)} assesses how natural subject motion, physical contact, and camera movement appear.
\emph{Appearance Realization (AR)} captures the visual finish of subjects and scenes, fidelity to reference images, and consistency of subject identity.
\emph{Visual Quality (VQ)} measures clarity, temporal stability, and structural integrity.
Beyond these scores, $J$ provides feedback on individual task requirements.
When a proxy is available, $J$ compares it with the final video to help $M$ identify motion, appearance, or physical artifacts that may originate in the proxy.

\textbf{Evaluation and Selection.}
We freeze the submitted candidate $C_t$ and run it on a fixed evaluation set $\mathcal{S}_{\mathrm{eval}}$ disjoint from $\mathcal{S}_{\mathrm{dev}}$.
Paired comparisons during development use the parent $P_t$ as the baseline, whereas selection always compares $C_t$ with the incumbent $F_t$.
The improver $M$ receives only the selection decision and a summary of relative performance, with no access to the evaluation tasks, generated videos, or per-task scores.

Let $\mathcal{D}=\{\mathrm{TC},\mathrm{MF},\mathrm{AR},\mathrm{VQ}\}$ denote the four evaluation dimensions.
For any evaluation metric $d$, let $Q_d(F)$ denote the mean score of $F$ on metric $d$ over the evaluation set $\mathcal{S}_{\mathrm{eval}}$.
The overall score is:
\begin{equation}
\label{eq:rv-score}
D(F)=\sum_{d\in\mathcal D}w_d Q_d(F),
\quad w_d\geq 0,\quad \sum_{d\in\mathcal D}w_d=1.
\end{equation}
Since overall gains can mask declines in individual dimensions,
we limit the drop in each score to $\epsilon_d$.
TC combines compliance with individual requirements and physical
plausibility, so we separately constrain its compliance component
$\mathrm{TC}_{\mathrm{items}}$, giving
$\mathcal{D}^{+}=\mathcal{D}\cup\{\mathrm{TC}_{\mathrm{items}}\}$.
Beyond average scores, we also guard against severe failures
on individual tasks.
Specifically, we bound increases in the number of tasks involving
video generation failures, severely corrupted videos, or
substantial reference mismatches relative to the incumbent.

Let $V(C_t,F_t)=1$ if all three count constraints hold and $0$ otherwise.
We accept $C_t$ if and only if
\begin{equation}
\label{eq:rv-accept}
\begin{aligned}
D(C_t)&>D(F_t),\quad V(C_t,F_t)=1,\\
Q_d(C_t)-Q_d(F_t)&\geq-\epsilon_d,\quad \forall d\in\mathcal D^+.
\end{aligned}
\end{equation}
Upon acceptance, $C_t$ replaces $F_t$ as the incumbent program.
A candidate that does not replace the incumbent may still excel in one dimension while keeping losses elsewhere within the prescribed limits.
We retain at most one such program per dimension as a potential parent or reference for future revisions.

\vspace{-6pt}
\subsection{Dual Inheritance of Programs and Knowledge}
\label{sec:rv-inheritance}

Reelvolve introduces dual inheritance of programs and knowledge, enabling the agent to continually evolve based on prior exploration.
The incumbent program selected through cross-task evaluation serves as the starting point for the next round of evolution.
Meanwhile, Reelvolve retains the knowledge accumulated during exploration, allowing even rejected revisions to provide valuable insights for subsequent experiments.

\textbf{Program Inheritance.}
Let $a_t=1$ if the candidate satisfies the selection criteria in Equation~\eqref{eq:rv-accept}, and $a_t=0$ otherwise, including rounds in which no candidate is submitted.
The incumbent program is updated as
$
F_{t+1}=
\begin{cases}
C_t, & a_t=1,\\
F_t, & a_t=0.
\end{cases}
$
The next round starts from $F_{t+1}$ by default.
Through new production traces, the improver examines how the inherited instructions, tools, and workflows perform on other tasks.

\textbf{Knowledge Inheritance.}
Each round begins with a new improver session that has access to the accumulated knowledge $K_t=(E_t,H_t,A_t)$.
The experimental records $E_t$ distinguish evidence obtained from local interventions, end-to-end program comparisons, and cross-task selection.
The hypothesis set $H_t$ records the status, supporting evidence, and sample size of each hypothesis.
The analysis tools $A_t$ include reusable scripts and instructions that enable the improver to examine new production traces.
At the end of each round, $M$ revisits unresolved hypotheses, records the evidence underlying each assessment, and proposes further experiments to address outstanding questions.
New evidence, revised hypotheses, and validated tools are incorporated into $K_{t+1}$ even when the incumbent program remains unchanged, \ie, $F_{t+1}=F_t$.
For example, suppose a direct intervention improves appearance, but the revised program fails to reproduce this improvement during end-to-end execution.
In the next round, the improver can first examine whether the program modified the generation request as intended.
If so, it can further investigate the conditions under which the strategy is effective.

\textbf{Inference.}
Upon completion of evolution, we deploy only the final incumbent program $F^\star$.
Given a new task, the agent constructs the scene, organizes the conditioning inputs, and submits a single generation request to $G$.
The evolved production program can be directly deployed without the improver $M$, the judge $J$, or access to the accumulated knowledge $K_t$.
\section{CVRSI-Bench}
\label{sec:cvrsi-bench}

To systematically evaluate both the video generation capabilities of code-video agents and their capacity for recursive self-improvement, we introduce CVRSI-Bench (Code-Video Recursive Self-Improvement Benchmark), which focuses on video creation tasks with complex spatiotemporal control requirements.

\textbf{Task Construction.}
CVRSI-Bench comprises 122 video creation tasks, each consisting of a detailed textual description, reference images, and video specifications.
The tasks cover diverse scenarios involving multi-subject interactions, complex camera movements, spatial coordination and occlusion, physical processes, and multi-shot narratives.
In designing these tasks, we place particular emphasis on creative scenarios where multiple spatiotemporal constraints are intertwined, taking into account subject identity and motion, interactions between objects, event timing and state changes, as well as camera movement and framing.
To assess how faithfully the generated videos realize the creative intent, we decompose the requirements of each task into fine-grained spatiotemporal constraints that can be individually verified in the final video.
The benchmark contains 1,653 control requirements in total, with an average of 13.5 per task.

\textbf{Evaluation Protocol.}
To evaluate the production capabilities acquired through recursive self-improvement, we partition CVRSI-Bench into two disjoint sets, a development set $\mathcal{S}_{\mathrm{dev}}$ and an evaluation set $\mathcal{S}_{\mathrm{eval}}$, containing 92 and 30 tasks, respectively.
The development set supports autonomous experimentation and production program revision, while the evaluation set is used for cross-task program selection and final performance assessment.
Throughout evolution, the improver $M$ has no access to the evaluation tasks or their per-task evaluation results.
By comparing agents at different stages of evolution on the same evaluation set, we track changes in both spatiotemporal control and video quality.

\begin{table*}[t]
    \centering
    \small
    \caption{Comparison of video generation methods on CVRSI-Bench
    with different video backbones.}
    \vspace{-4pt}
    \label{tab:main_results}
    \definecolor{ProxyBG}{HTML}{F3F3F3}
    \definecolor{AgentBG}{HTML}{EFF4FA}
    \definecolor{RSIBG}{HTML}{FFF4E8}
    \renewcommand{\arraystretch}{1.18}
    \setlength{\tabcolsep}{4.5pt}
    \resizebox{\textwidth}{!}{%
    \begin{tabular}{lllccccccc}
        \toprule
        \textbf{Category} & \textbf{Method} & \textbf{Agent LLM}
        & \textbf{TC} $\uparrow$ & \textbf{MF} $\uparrow$
        & \textbf{AR} $\uparrow$ & \textbf{VQ} $\uparrow$
        & \textbf{Overall} $\uparrow$
        & \textbf{LLM Cost (\$)} & \textbf{\#Video Gens} \\
        \midrule

        \multicolumn{10}{c}{\textbf{MiniMax H3 as Video Backbone}} \\
        \midrule

        \rowcolor{ProxyBG}
        Proxy-free & MiniMax H3 & --
        & 70.6 & 61.8 & \underline{65.0} & 64.7
        & 67.1 & 0.0 & 1.0 \\

        \addlinespace[2.5pt]
        \rowcolor{AgentBG}
        & VideoCoCo & GPT-6.2 Sol
        & 84.4 & 61.1 & 58.6 & 65.3
        & 72.7 & 0.6 & 1.0 \\

        \rowcolor{AgentBG}
        & Code Video Model & GPT-6 Astra
        & 84.7 & 56.7 & 42.1 & 65.6
        & 68.6 & 4.9 & 1.0 \\

        \rowcolor{AgentBG}
        \multirow{-3}{*}{Code-Video Agent}
        & Coda-DaVinci & GPT-6.2 Sol
        & 87.3 & \textbf{63.9} & \underline{65.0} & \underline{67.8}
        & \underline{76.2} & 34.7 & 6.0 \\

        \addlinespace[2.5pt]
        \rowcolor{RSIBG}
        & \textbf{Reelvolve-{\boldmath$F_0$} (Ours)} & GPT-6.2 Sol
        & \underline{87.5} & 60.1 & 46.4 & 65.7
        & 71.7 & 0.7 & 1.0 \\

        \rowcolor{RSIBG}
        \multirow{-2}{*}{Code-Video Agent RSI}
        & \textbf{Reelvolve-{\boldmath$F^{\star}$} (Ours)} & GPT-6.2 Sol
        & \textbf{88.1} & \underline{62.9} & \textbf{66.4} & \textbf{68.6}
        & \textbf{76.8} & 1.4 & 1.0 \\

        \midrule
        \multicolumn{10}{c}{\textbf{Seedance 2.5 as Video Backbone}} \\
        \midrule

        \rowcolor{ProxyBG}
        Proxy-free & Seedance 2.5 & --
        & 76.3 & 64.2 & 69.8 & 68.1
        & 71.7 & 0.0 & 1.0 \\

        \addlinespace[2.5pt]
        \rowcolor{AgentBG}
        & VideoCoCo & GPT-6 Astra
        & 86.4 & 60.8 & 65.3 & 66.7
        & 75.1 & 2.8 & 1.0 \\

        \rowcolor{AgentBG}
        & Code Video Model & GPT-6 Astra
        & 86.6 & 60.3 & 50.6 & 66.7
        & 72.2 & 4.9 & 1.0 \\

        \rowcolor{AgentBG}
        \multirow{-3}{*}{Code-Video Agent}
        & Coda-DaVinci & GPT-6 Astra
        & 88.8 & \underline{66.1} & \textbf{71.9} & \underline{69.2}
        & \underline{78.9} & 52.6 & 3.8 \\

        \addlinespace[2.5pt]
        \rowcolor{RSIBG}
        & \textbf{Reelvolve-{\boldmath$F_0$} (Ours)} & GPT-6 Astra
        & \underline{89.0} & 63.1 & 62.9 & 68.9
        & 76.6 & 2.1 & 1.0 \\

        \rowcolor{RSIBG}
        \multirow{-2}{*}{Code-Video Agent RSI}
        & \textbf{Reelvolve-{\boldmath$F^{\star}$} (Ours)} & GPT-6 Astra
        & \textbf{93.3} & \textbf{66.4} & \underline{70.8} & \textbf{70.8}
        & \textbf{81.2}& 5.9 & 1.0 \\
        \bottomrule
    \end{tabular}%
    }
\end{table*}

\section{Experiments}

\subsection{Experimental Setup}
\label{sec:experimental-setup}

\noindent\textbf{Implementation Details.}
We consider two video backbones, MiniMax H3~\citep{minimaxh3} and Seedance 2.5~\citep{seedance25}, and independently conduct seven rounds of program evolution for each.
The production agents in the two settings are powered by GPT-6.2 Sol~\citep{gpt62sol} and GPT-6 Astra~\citep{gpt6astra}, respectively.
We use Claude Opus 5.5~\citep{opus55} as the default model for the improver $M$.
The production agents use Three.js to construct 3D scenes and render proxy videos.
The final videos are generated at a resolution of 720p.
In our experiments, we adopt a \emph{minimal initialization} with limited hand-designed production priors.
The initial production program $F_0$ provides only the essential tools and brief, general instructions outlining the basic responsibilities of scene construction and video conditioning.
The agent autonomously decides how much detail to model, how to represent dynamic relationships, and how to use the available conditioning inputs.
In each round, we sample eight tasks from the development set and allow the improver $M$ to make up to 24 calls to the video model during autonomous experimentation.
For program selection, we set the maximum allowable drop to 3 points for each evaluation dimension and $\mathrm{TC}_{\mathrm{items}}$.
All foundation model parameters remain fixed throughout evolution.

\noindent\textbf{Baselines.}
We compare Reelvolve with two categories of methods.
The first consists of direct generation methods (\emph{Proxy-free}), where video foundation models generate videos directly from the original textual descriptions and reference images.
The second comprises code-video agents that use proxy videos to guide video generation, including VideoCoCo~\citep{videococo}, Code Video Model~\citep{cvm}, and Coda-DaVinci~\citep{codadavinci}.
To quantify the gains from recursive self-improvement, we compare the initial production program $F_0$ with the final incumbent program $F^\star$ on the same evaluation tasks, keeping both the production agent's LLM and the video backbone fixed within each setting.

\noindent\textbf{Evaluation Metrics.}
We adopt the multidimensional evaluation framework described in Section~\ref{sec:rv-selection}, with Gemini 4 Argon~\citep{gemini4argon} serving as the judge $J$.
We assign equal weight to adherence to creative intent and video generation quality in the overall score.
Task and Control Compliance (TC) accounts for 50\% of the overall score and combines adherence to individual task requirements (70\%) with physical plausibility (30\%).
Since the stiff motion and crude appearance introduced by simplified modeling can carry over to the final video, we assign 20\% each to Motion Fidelity (MF) and Appearance Realization (AR).
The remaining 10\% is allocated to Visual Quality (VQ), which captures visual clarity, structural integrity, and temporal stability.
To assess inference efficiency, we report the average cost of LLM calls per task (\emph{LLM Cost}, in USD), estimated using publicly listed API prices, and the average number of videos generated per task (\emph{\#Video Gens}).
Both metrics exclude the overhead of offline evolution and external evaluation.

\subsection{Main Results}
\label{sec:main-results}

\noindent\textbf{Comparison with Existing Methods.}
As shown in Table~\ref{tab:main_results}, Reelvolve achieves the highest overall score with both MiniMax H3 and Seedance 2.5, outperforming all baselines in Task and Control Compliance (TC) and Visual Quality (VQ).
Coda-DaVinci~\citep{codadavinci} employs specialized modeling strategies for different types of entities and achieves higher overall scores than the initial agent $F_0$ in both settings.
Starting from $F_0$, which specifies only the agent's basic production responsibilities, Reelvolve surpasses this baseline through autonomous experimentation and recursive program evolution while keeping all foundation model parameters fixed.

\begin{figure*}[!h]
    \centering
    \includegraphics[width=1\linewidth]{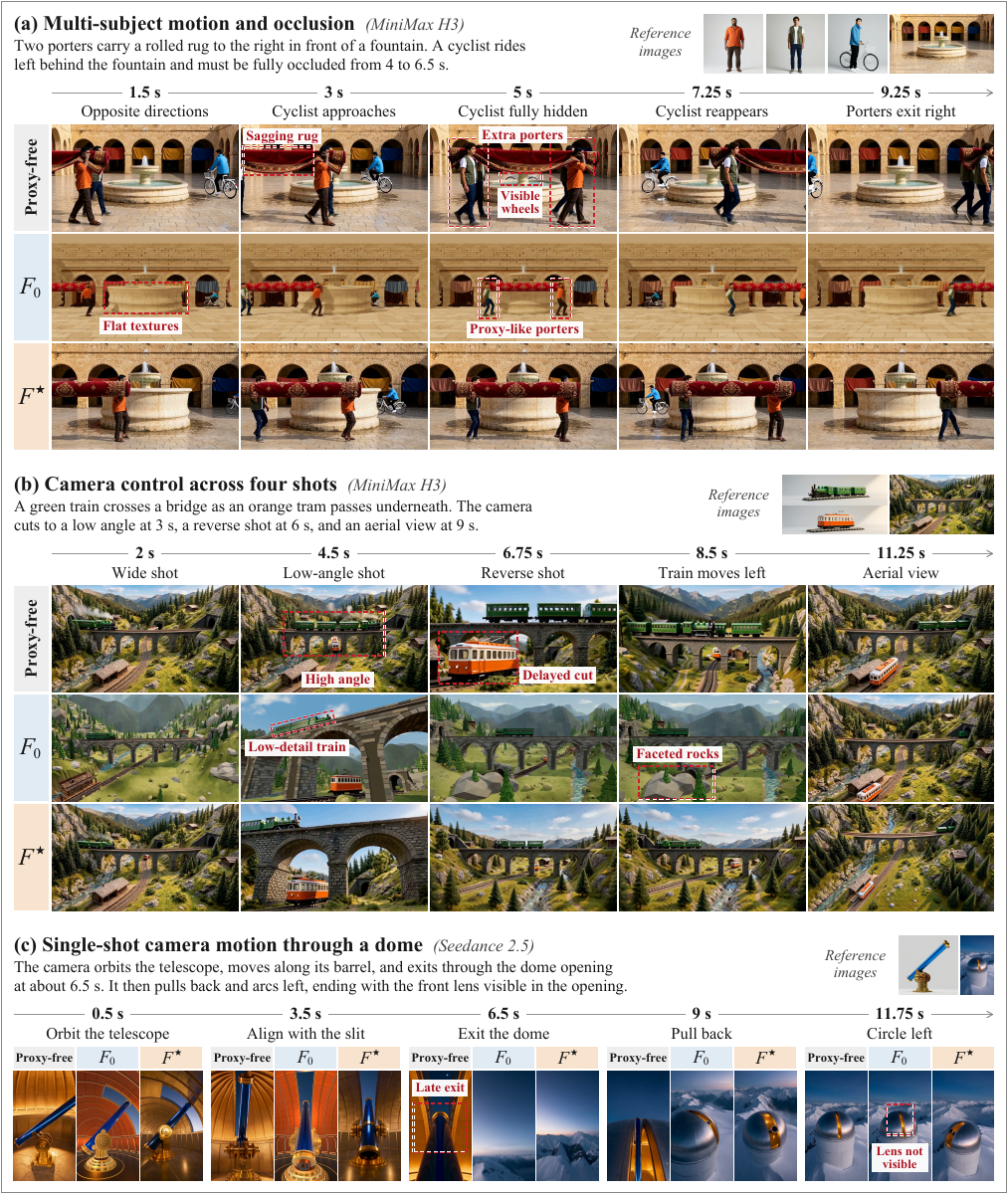}
    \caption{Qualitative comparison on CVRSI-Bench.
We compare proxy-free generation with the initial ($F_0$) and evolved ($F^\star$) production programs at matched timestamps.
The timelines indicate the intended events and camera views.
Red dashed boxes highlight violations of task requirements or visual artifacts inherited from the proxy videos.
Through recursive evolution, Reelvolve better realizes visual details while maintaining precise spatiotemporal control.}
\label{fig:qualitative}
\end{figure*}

\noindent\textbf{Effectiveness of Recursive Self-Improvement.}
Compared with direct generation (\emph{Proxy-free}), the initial agent $F_0$ improves adherence to creative requirements in both settings, but at the cost of substantial declines in Motion Fidelity (MF) and Appearance Realization (AR).
With MiniMax H3, for example, $F_0$ increases TC from 70.6 to 87.5, while AR drops from 65.0 to 46.4.
This observation is consistent with \emph{over-following}, a common challenge for existing code-video agents discussed in the introduction.
After recursive program evolution, $F^\star$ further improves TC to 88.1 and restores AR to 66.4, surpassing the proxy-free baseline.
Across both video backbones, $F^\star$ outperforms both $F_0$ and direct generation on all four metrics, demonstrating that Reelvolve can improve video quality while retaining the advantages of precise spatiotemporal control.

\noindent\textbf{Performance-Cost Trade-off.}
Coda-DaVinci is the strongest baseline in both settings, ranking second only to $F^\star$ in overall score.
Notably, Coda-DaVinci employs \emph{intra-task refinement} at inference time to improve the generated video.
An independent critic evaluates candidate videos against the creative requirements, and the production agent uses this feedback to revise the scene program or conditioning inputs and regenerate the video as needed.
In contrast, Reelvolve uses feedback from videos generated across multiple tasks during offline evolution to refine the shared production program $F$, allowing the agent to directly reuse validated production strategies on new tasks.
With MiniMax H3 and Seedance 2.5, Coda-DaVinci generates an average of 6.0 and 3.8 videos per task, respectively, whereas $F^\star$ requires only a single video generation per task in both settings.
Compared with Coda-DaVinci, $F^\star$ reduces the average cost of LLM calls per task by 96.0\% and 88.8\%, respectively.

\begin{figure*}[!h]
    \centering
    \includegraphics[width=\textwidth]{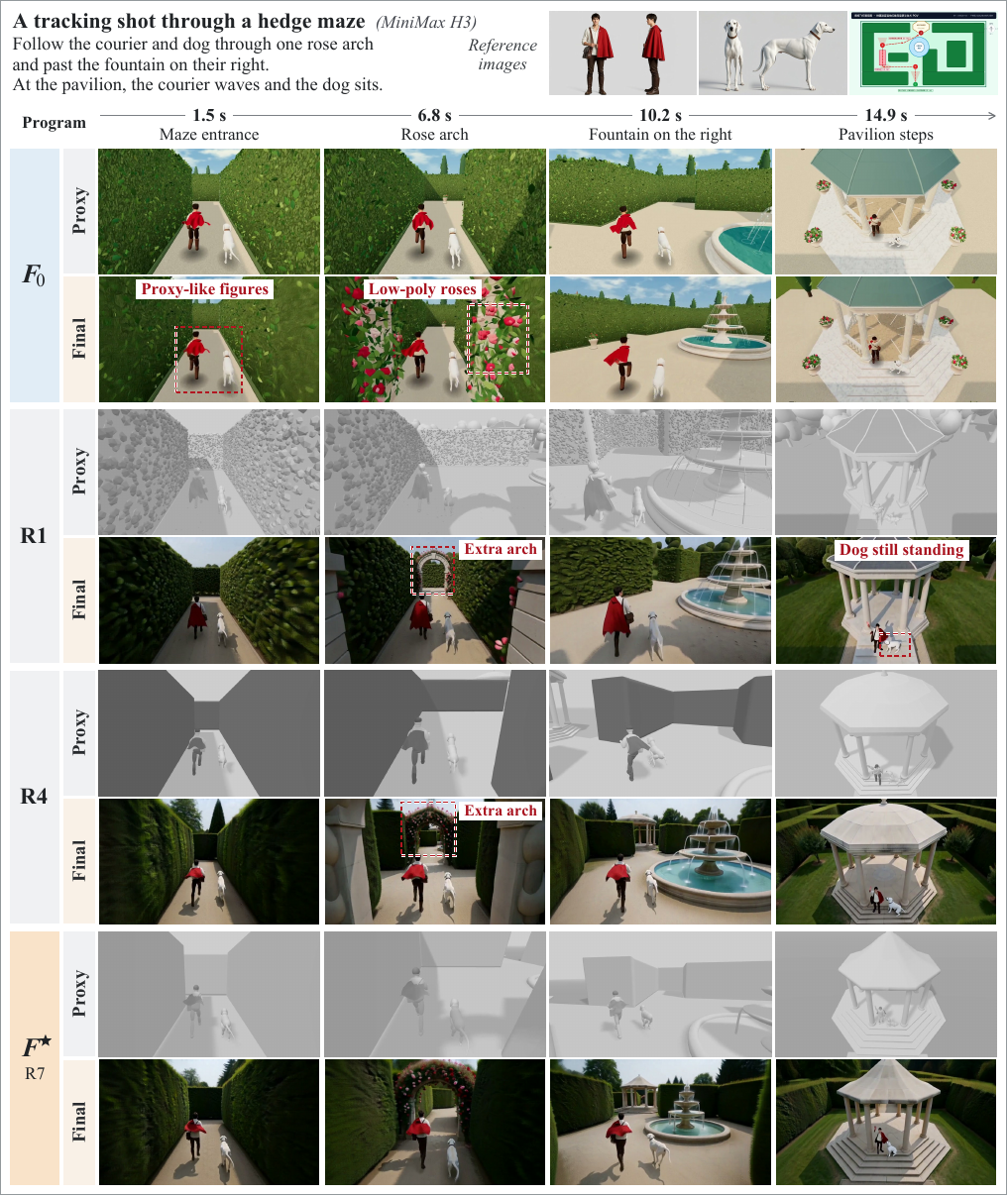}
    \caption{Evolution of proxy and final videos on a hedge maze task.
Across rounds, Reelvolve progressively delegates appearance details to the video model while refining explicit control over camera framing, subject motion, and physical interactions.
Each pair of rows shows time-aligned frames from the proxy and final videos.
Red dashed boxes highlight representative generation errors.}
    \label{fig:rv-evolution-visual}
\end{figure*}

\begin{table*}[t]
  \centering
  \small
  \caption{Program revisions over seven rounds with MiniMax H3.
  Checkmarks indicate revised stages. Each $\Delta$ compares the candidate with the incumbent on the same tasks.
  The last row sums the displayed changes for accepted revisions.}
  \label{tab:rv-evolution}
  \begingroup
  \definecolor{rvInk}{HTML}{393D42}
  \definecolor{rvGreen}{HTML}{1B563A}
  \definecolor{rvRed}{HTML}{902E37}
  \definecolor{rvGray}{HTML}{51565B}
  \newcommand{\rvChanged}{\textcolor{rvInk}{$\checkmark$}}
  \newcommand{\rvDelta}[3][3.80em]{%
    \colorbox[HTML]{#2}{\makebox[#1][c]{\rule[-.35em]{0pt}{1.36em}#3}}}
  \fontsize{8.5pt}{10pt}\selectfont
  \newcommand{\rvARNet}{\textbf{\boldmath$+19.98$}}
  \newlength{\rvARWidth}
  \settowidth{\rvARWidth}{\rvARNet}
  \addtolength{\rvARWidth}{0.8em}
  \ifdim\rvARWidth<4.2em\relax
    \setlength{\rvARWidth}{4.2em}
  \fi
  \setlength{\fboxsep}{0pt}
  \setlength{\tabcolsep}{2.6pt}
  \renewcommand{\arraystretch}{1.25}
  \begin{tabular*}{\textwidth}{@{\extracolsep{\fill}}clccc%
    @{\extracolsep{0pt}\hspace{1pt}}c%
    @{\hspace{1pt}}c@{\hspace{1pt}}c@{\hspace{1pt}}c%
    @{\extracolsep{\fill}\hspace{5pt}}c@{}}
    \toprule
    \textbf{Round} & \textbf{Main revision} & $F_{\mathrm{code}}$ & $F_{\mathrm{video}}$
    & $\Delta\mathrm{TC}$ & $\Delta\mathrm{MF}$ & $\Delta\mathrm{AR}$ & $\Delta\mathrm{VQ}$
    & $\Delta\mathrm{Overall}$ & \textbf{Decision} \\
    \midrule
    \textcolor{rvGreen}{R1} & Select gray or color proxies by style & \rvChanged & \rvChanged
      & \rvDelta{F6E3E5}{$-1.27$}
      & \rvDelta{E0F0E5}{$+1.81$}
      & \rvDelta[\rvARWidth]{B8DFC6}{$+14.43$}
      & \rvDelta{FCF0F1}{$-0.42$}
      & \rvDelta[4.63em]{CDE8D6}{\textbf{\boldmath$+2.57$}} & \textcolor{rvGreen}{Accepted} \\
    \textcolor{rvGreen}{R2} & Smooth surfaces and soften shadows & \rvChanged &
      & \rvDelta{FCF0F1}{$-0.17$}
      & \rvDelta{EEF8F0}{$+0.14$}
      & \rvDelta[\rvARWidth]{CDE8D6}{$+5.66$}
      & \rvDelta{E0F0E5}{$+1.11$}
      & \rvDelta[4.63em]{E0F0E5}{\textbf{\boldmath$+1.19$}} & \textcolor{rvGreen}{Accepted} \\
    \textcolor{rvGray}{R3} & Constrain limb lengths during motion & \rvChanged &
      & ---
      & ---
      & ---
      & ---
      & --- & \textcolor{rvGray}{\emph{Not submitted}} \\
    \textcolor{rvGreen}{R4} & Check keyframes and revise the scene & \rvChanged & \rvChanged
      & \rvDelta{E0F0E5}{$+1.77$}
      & \rvDelta{F6E3E5}{$-1.39$}
      & \rvDelta[\rvARWidth]{EEF8F0}{$+0.03$}
      & \rvDelta{FCF0F1}{$-0.28$}
      & \rvDelta[4.63em]{EEF8F0}{\textbf{\boldmath$+0.58$}} & \textcolor{rvGreen}{Accepted} \\
    \textcolor{rvRed}{R5} & Speed up proxy playback by 12\% & \rvChanged &
      & \rvDelta{F6E3E5}{$-1.82$}
      & \rvDelta{E0F0E5}{$+1.11$}
      & \rvDelta[\rvARWidth]{F1D0D4}{$-3.65$}
      & \rvDelta{E0F0E5}{$+1.39$}
      & \rvDelta[4.63em]{F6E3E5}{\textbf{\boldmath$-1.27$}} & \textcolor{rvRed}{Rejected} \\
    \textcolor{rvGreen}{R6} & Inspect frames around brief contacts & \rvChanged &
      & \rvDelta{FCF0F1}{$-0.07$}
      & \rvDelta{E0F0E5}{$+1.39$}
      & \rvDelta[\rvARWidth]{F6E3E5}{$-1.15$}
      & \rvDelta{E0F0E5}{$+1.39$}
      & \rvDelta[4.63em]{EEF8F0}{\textbf{\boldmath$+0.15$}} & \textcolor{rvGreen}{Accepted} \\
    \textcolor{rvGreen}{R7} & Retain color only for flat 2D styles & \rvChanged &
      & \rvDelta{EEF8F0}{$+0.29$}
      & \rvDelta{EEF8F0}{$+0.83$}
      & \rvDelta[\rvARWidth]{E0F0E5}{$+1.01$}
      & \rvDelta{E0F0E5}{$+1.11$}
      & \rvDelta[4.63em]{EEF8F0}{\textbf{\boldmath$+0.63$}} & \textcolor{rvGreen}{Accepted} \\
    \midrule
    \multicolumn{4}{@{}l}{\textbf{Cumulative change across accepted revisions}}
    & \rvDelta{EEF8F0}{\textbf{\boldmath$+0.55$}} & \rvDelta{CDE8D6}{\textbf{\boldmath$+2.78$}} & \rvDelta[\rvARWidth]{B8DFC6}{\rvARNet} & \rvDelta{CDE8D6}{\textbf{\boldmath$+2.91$}} & \rvDelta[4.63em]{CDE8D6}{\textbf{\boldmath$+5.12$}} & \\
    \bottomrule
  \end{tabular*}
  \endgroup
\end{table*}

\begin{table}[t]
    \centering
    \small
    \caption{Cross-stage co-evolution with MiniMax H3.
    Within each group, $\Delta_{\mathrm{video}}$ is the change in overall score when switching from the initial to the evolved $F_{\mathrm{video}}$.}
    \label{tab:rv-cross-stage}
    \begingroup
    \fontsize{8.5pt}{10pt}\selectfont
    \setlength{\fboxsep}{0pt}
    \setlength{\tabcolsep}{1.5pt}
    \renewcommand{\arraystretch}{1}
    \newcommand{\rvVideoDelta}[3]{%
        \colorbox[HTML]{#1}{\makebox[3.12em][c]{%
        \rule[-.32em]{0pt}{1.30em}\textcolor[HTML]{#2}{\textbf{#3}}}}}
    \begin{tabular*}{\linewidth}{@{\extracolsep{\fill}}cccccccc@{}}
        \toprule
        $F_{\mathrm{code}}$ & $F_{\mathrm{video}}$
        & \textbf{TC} & \textbf{MF} & \textbf{AR} & \textbf{VQ}
        & \textbf{Overall} & $\Delta_{\mathrm{video}}$ \\
        \midrule
        \multirow{2}{*}{Initial}
        & Initial & 87.5 & 60.1 & 46.4 & 65.7 & 71.7 & --- \\
        & Evolved & 85.9 & 59.2 & 44.5 & 65.8 & 70.2
        & \rvVideoDelta{F6E3E5}{902E37}{\textminus{}1.5} \\
        \midrule
        \multirow{2}{*}{Evolved}
        & Initial & 86.9 & 60.8 & 65.6 & 67.2 & 75.4 & --- \\
        & Evolved & \textbf{88.1} & \textbf{62.9} & \textbf{66.4}
        & \textbf{68.6} & \textbf{76.8}
        & \rvVideoDelta{E0F0E5}{1B563A}{+1.4} \\
        \bottomrule
    \end{tabular*}
    \endgroup
\end{table}

\noindent\textbf{Qualitative Comparison.}
Figure~\ref{fig:qualitative} illustrates how recursive evolution improves the coordination between spatiotemporal control and visual generation.
In (a) and (b), proxy-free generation fails to fully occlude the cyclist and reproduce the prescribed low-angle shot, respectively.
Although $F_0$ satisfies these constraints, it also retains the simplified human figures, low-detail train, and faceted rocks of the proxy videos, exhibiting characteristic \emph{over-following}.
In contrast, $F^\star$ preserves the intended spatiotemporal relationships while producing more realistic and detailed visuals.
In (c), proxy-free generation delays the camera's exit from the dome, while $F_0$ fails to achieve the intended final composition.
$F^\star$ satisfies both constraints, exiting the dome at the prescribed time and revealing the telescope's front lens through the opening in the final frame.

\subsection{Ablation Study}

\begin{figure}[t]
    \centering
    \includegraphics[width=0.9\linewidth]{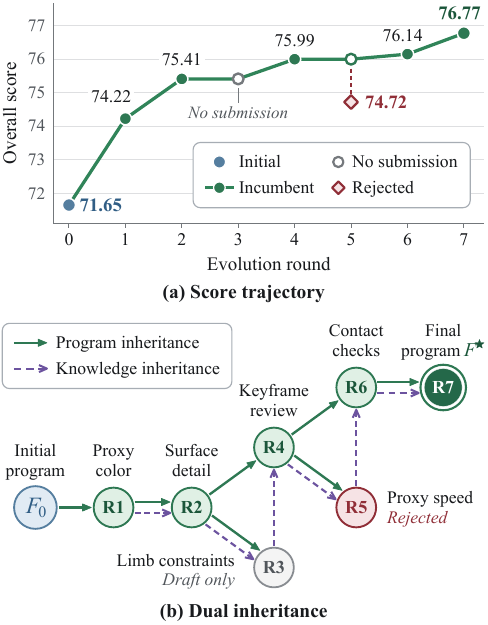}
    \caption{Evolution dynamics.
    (a) The curve tracks the incumbent's overall score on the evaluation set.
    (b) Solid green arrows indicate program inheritance, while dashed purple arrows trace knowledge inheritance across consecutive rounds.}
    \label{fig:rv-evolution}
\end{figure}

\noindent\textbf{Evolution Dynamics.}
To examine how Reelvolve progressively improves its production capabilities through experience, we track program revisions, performance changes, and knowledge accumulation over seven rounds of evolution with MiniMax H3.
As shown in Figure~\ref{fig:rv-evolution} and Table~\ref{tab:rv-evolution}, Reelvolve updated its incumbent program five times, raising its overall score from 71.7 to 76.8.
Notably, although no candidate was submitted in R3 and the candidate in R5 was rejected, both rounds contributed new hypotheses and experimental evidence that were inherited by subsequent rounds.
This illustrates how Reelvolve continues to accumulate knowledge even when the incumbent program remains unchanged.

Figure~\ref{fig:rv-evolution-visual} further illustrates how the division of control between code and the video model evolves across rounds.
With $F_0$, the generated video closely reproduces the crude appearance of the figures and vegetation in the proxy.
R1 adopts a grayscale proxy, leaving appearance details to the video model.
Subsequent revisions introduce keyframe and contact checks, enabling the agent to refine camera framing, subject motion, and physical interactions.
In the $F^\star$ example, the courier and dog pass through a single rose arch and perform the requested actions at the pavilion while maintaining a realistic appearance.

\begin{figure*}[t]
    \centering
    \includegraphics[width=\textwidth]{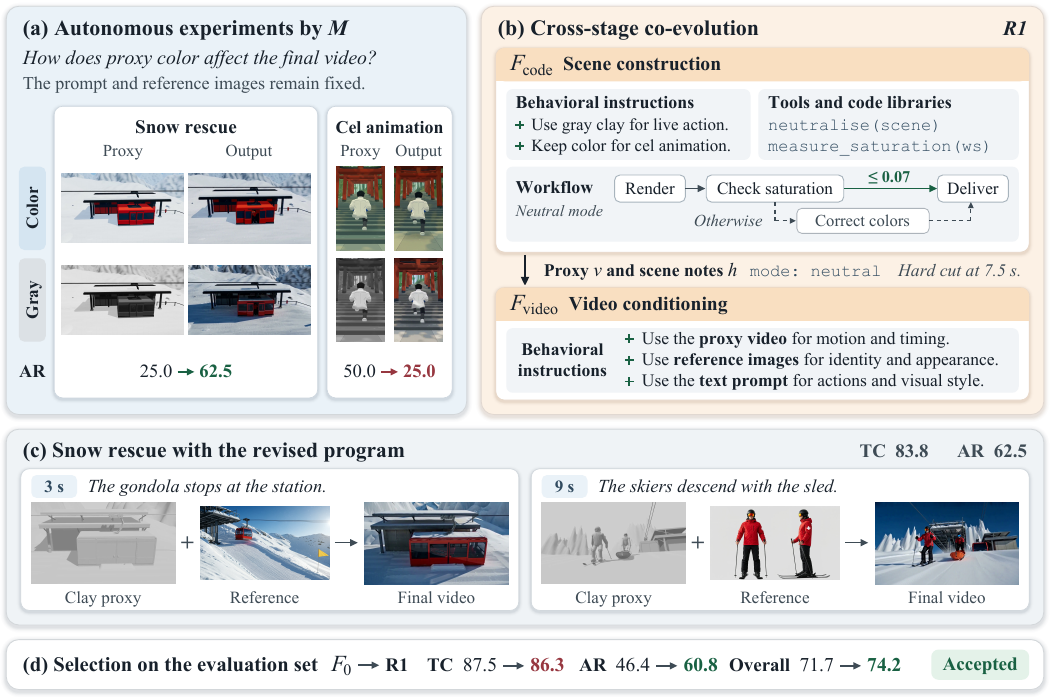}
    \caption{Cross-stage co-evolution in the first round with MiniMax H3.
    (a) Desaturating the proxy has opposite effects on AR in two development tasks.
    (b) Green plus signs mark new behavioral instructions in both stages. $M$ also adds rendering tools and a saturation check to $F_{\mathrm{code}}$.
    (c) In the snow rescue, the newly rendered gray proxy passes the check, bypassing the dashed correction branch.
    (d) The revised program earns a higher overall score than $F_0$ across the evaluation tasks.}
    \label{fig:rv-case-study}
\end{figure*}

\noindent\textbf{Cross-Stage Co-Evolution.}
To examine how scene construction and video conditioning interact, we evaluate all four combinations of $F_{\mathrm{code}}$ and $F_{\mathrm{video}}$ drawn from $F_0$ and $F^\star$.
As shown in Table~\ref{tab:rv-cross-stage}, replacing only the scene construction module raises AR by 19.2 points but lowers TC by 0.6 points.
With the initial $F_{\mathrm{code}}$, switching to the evolved $F_{\mathrm{video}}$ lowers the overall score by 1.5 points.
With the evolved $F_{\mathrm{code}}$, the same change raises the overall score by 1.4 points and yields the highest scores across all four dimensions.
This reversal suggests that the effectiveness of an evolved production strategy depends on its compatibility with other stages of the workflow.
These results highlight the importance of jointly evolving scene construction and video conditioning in code-video agents.

\begin{table}[t]
  \centering
  \caption{Transferability across LLMs with MiniMax H3.
  $F^\star$ was evolved using GPT-6.2 Sol as the production agent's LLM.
  For each LLM, $\Delta$ measures the change from $F_0$ to $F^\star$ on the CVRSI-Bench evaluation set.}
  \label{tab:rv-llm-transfer}
  \begingroup
  \fontsize{8.5pt}{10pt}\selectfont
  \setlength{\tabcolsep}{1.1pt}
  \setlength{\fboxsep}{0pt}
  \renewcommand{\arraystretch}{1.09}
  \newcommand{\rvTGain}[1]{\textcolor[HTML]{1B563A}{+#1}}
  \newcommand{\rvTLoss}[1]{\textcolor[HTML]{902E37}{\textminus{}#1}}
  \newcommand{\rvTTotal}[1]{%
    \colorbox[HTML]{E0F0E5}{\makebox[3.28em][c]{%
    \rule[-.29em]{0pt}{1.14em}\textcolor[HTML]{1B563A}{\textbf{+#1}}}}}
  \begin{tabular*}{\linewidth}{@{\extracolsep{\fill}}ccccccc@{}}
    \toprule
    \textbf{Agent LLM} & \textbf{Program} & \textbf{TC} & \textbf{MF}
    & \textbf{AR} & \textbf{VQ} & \textbf{Overall} \\
    \midrule
    \multirow{3}{*}{GPT-6.2 Sol}
    & $F_0$     & 87.5 & 60.1 & 46.4 & 65.7 & 71.7 \\
    & $F^\star$ & 88.1 & 62.9 & 66.4 & 68.6 & \textbf{76.8} \\
    & $\Delta$  & \rvTGain{0.6} & \rvTGain{2.8} & \rvTGain{20.0} & \rvTGain{2.9} & \rvTTotal{5.1} \\
    \specialrule{.27pt}{2pt}{2pt}
    \multirow{3}{*}{Claude Opus 5.5}
    & $F_0$     & 84.4 & 60.3 & 49.1 & 65.6 & 70.6 \\
    & $F^\star$ & 81.2 & 63.2 & 68.5 & 67.8 & \textbf{73.7} \\
    & $\Delta$  & \rvTLoss{3.2} & \rvTGain{2.9} & \rvTGain{19.4} & \rvTGain{2.2} & \rvTTotal{3.1} \\
    \specialrule{.27pt}{2pt}{2pt}
    \multirow{3}{*}{\shortstack{DeepSeek V4.1\\Flash (1214)}}
    & $F_0$     & 82.8 & 55.8 & 43.2 & 64.4 & 67.7 \\
    & $F^\star$ & 85.8 & 61.7 & 63.3 & 67.5 & \textbf{74.7} \\
    & $\Delta$  & \rvTGain{3.0} & \rvTGain{5.9} & \rvTGain{20.1} & \rvTGain{3.1} & \rvTTotal{7.0} \\
    \bottomrule
  \end{tabular*}
  \endgroup
\end{table}

\noindent\textbf{Transferability across LLMs.}
To investigate whether the evolved production strategies generalize across LLMs, we replace the production agent's LLM, GPT-6.2 Sol, with Claude Opus 5.5 or DeepSeek V4.1 Flash (1214)~\citep{deepseek41flash}, keeping MiniMax H3 fixed and performing no further evolution.
As shown in Table~\ref{tab:rv-llm-transfer}, $F^\star$ consistently outperforms $F_0$ in overall score, with gains of 3.1 points for Opus and 7.0 points for DeepSeek.
Although the changes in spatiotemporal control vary across LLMs, both models exhibit consistent improvements across all three video quality metrics.
In particular, AR improves by 19.4 and 20.1 points, respectively, closely matching the 20.0-point gain observed with GPT-6.2 Sol.
These results suggest that Reelvolve encodes transferable production strategies in executable programs, enabling different LLMs to benefit directly from prior evolution without further optimization.

\noindent\textbf{Case Study.}
We examine the first round of evolution to illustrate how $M$ coordinates revisions across production stages through autonomous experimentation (Figure~\ref{fig:rv-case-study}).
In the snow rescue task, the generated skiers and gondola retained the proxy's coarse geometry and flat shading despite an explicit request for photorealism.
To investigate whether proxy color contributed to this over-following, $M$ replayed generation requests for eight development tasks, changing only the proxy videos to grayscale.
AR improved on five tasks, remained unchanged on two, and declined on a task requiring 2D animation with flat colors.
This contrast suggests that the value of color cues in the proxy depends on the intended visual style.

Guided by this finding, $M$ jointly revised both production stages.
In $F_{\mathrm{code}}$, $M$ introduced a style-dependent rendering strategy, developed reusable tools for gray clay rendering, and incorporated automatic saturation checks and conditional color correction into the workflow.
Meanwhile, $M$ revised the behavioral instructions in $F_{\mathrm{video}}$ to explicitly assign control responsibilities to different conditioning inputs.
For example, in the snow rescue task, the proxy guides camera motion and the cut at $7.5$\,s, while separate reference images specify the appearance of the gondola and the lead skier.
Through this single round of evolution, the agent translated experimental findings into a reusable production strategy that jointly refines what the proxy conveys and how the video model is instructed to use it.
\section{Design Principles for Code-Video Agent RSI}
\label{sec:design_principles}

The experiments above demonstrate how Reelvolve evolves production strategies under a given rendering environment and video foundation models. Looking beyond this particular instantiation, as underlying large language models and video generators continue to advance, concrete production strategies learned for a single backbone are likely to shift accordingly. What transfers more durably across systems is the design of the outer self-improvement harness that supports continual exploration and program revision. Drawing on our experience in building and evolving Reelvolve, we summarize four design principles for recursive self-improvement in code-video agents across cross-stage coupling, the evolution space, empirical exploration, and evaluation feedback.

\paragraph{(1) Treat code-video agents as tightly coupled multi-component systems and favor cross-stage co-evolution over isolated optimization.}
A code-video agent is inherently a cascaded system spanning scene modeling, visual representation, conditioning organization, and video synthesis, with stages linked by implicit conventions for how information is conveyed. Upstream choices in proxy representation (such as whether to retain or strip color, or whether to render fine textures versus simplified geometric forms) directly reshape the visual inputs and ambiguities faced by the downstream video conditioning module. Consequently, whenever upstream representations change, the downstream allocation of roles across the proxy video, reference images, and textual instructions must adjust in tandem; keeping an unadapted downstream policy can bring visual priors from the proxy into conflict with textual constraints and degrade the final video. Evolving scene construction or video conditioning in isolation therefore oversimplifies the underlying problem: it misses improvements that require coordinated multi-stage changes and risks breaking cross-stage compatibility even when a single component appears to improve locally. The harness should treat coupled stages and their intermediate handoff conventions as a joint unit of revision and evaluation, enabling the system as a whole to converge toward a coherent collaborative strategy.

\paragraph{(2) Construct a multi-level program evolution space across granularities rather than limiting updates to instruction modifications.}
Core obstacles in code-video generation, including excessive transfer of proxy appearance to the final video, key events obscured under complex camera movements, and physical artifacts during brief interactions, are rooted in low-level mechanisms such as rendering representations, geometric computation, and temporal sampling, and cannot be fundamentally resolved by rewriting natural-language behavioral instructions alone. On the one hand, pixel-level visual conditioning priors often override textual prohibitions, making prompts alone insufficient to suppress crude appearance inherited from the proxy video. On the other hand, occlusion and contact defects in long-horizon, multi-subject scenes are difficult to prevent reliably through high-level instructional reminders. Accordingly, the harness should freeze only a minimal external contract covering the task interface, video model protocol, and resource budget, while natively supporting evolution across multiple levels of abstraction: \emph{behavioral instructions}, \emph{reusable tools and code libraries}, and \emph{intra-stage multi-session workflows}. From a harness engineering perspective, this also shifts the role of the human designer: rather than hardcoding a single universal production pipeline in advance, the designer establishes clear, safe external contracts and leaves the agent to decide at which level of abstraction to intervene for a given problem.

\paragraph{(3) Turn the production pipeline itself into an experimental tool, and encourage competing hypotheses to counter model exploration biases.}
Unlike deterministic coding tasks, the effect of a code revision on a black-box video model cannot be inferred by reading the program alone: while the impact of editing scene code on rendered frames is predictable, how that change alters the video model's compliance and visual naturalness can only be observed through actual synthesis. The harness should therefore leverage intermediate artifacts naturally produced along the pipeline, such as scene code, rendered frames, proxy videos, and generation requests, so that the agent can diagnose failures incrementally at low cost: issues verifiable through code inspection or local rendering should be resolved before invoking the video model, and when probing the generator's response is necessary, the agent should run controlled comparisons that vary a single visual or textual factor while holding all other conditions fixed. Furthermore, different foundation models acting as the improver exhibit distinct prior preferences. In our exploration across improver models, for example, when generated videos retained the crude texture of the proxy, some models (such as GPT-6.2 Sol) tended to enrich 3D detail and material realism, whereas others (such as Claude Opus 5.5) favored stripping away color and surface cues. Leaving an agent to follow its own default inclinations risks premature convergence onto a single trajectory. Designing exploration mechanisms that prompt the agent to formulate opposing competing hypotheses and actively seek counter-evidence capable of falsifying its initial intuition is therefore essential for overcoming model-specific biases and improving autonomous discovery.

\paragraph{(4) Design the judge and diagnostic system as an implicit optimization objective that balances core targets, evaluation completeness, and selection robustness.}
In reinforcement learning, missing dimensions or distorted scales in a reward function induce reward hacking; in language-driven recursive self-improvement, evaluation metrics and diagnostic feedback similarly act as an implicit optimization objective guiding program revisions, where blind spots or skews can drive an agent toward degraded strategies through seemingly plausible reasoning. While designing accurate metrics around primary targets (such as task and control compliance) is essential, the completeness of the evaluation dimensions is equally important. If evaluation verifies only explicit requirement checklists without accounting for physical plausibility, the agent may exploit physically implausible geometric shortcuts to obtain nominal gains; if diagnostics emphasize the visual costs of a proxy without symmetrically reflecting its control benefits, or report attribution only in relative proportions rather than actual score impact, the agent can be misled into discarding proxies or pursuing unproductive directions; and in cross-task selection, because video synthesis variance is often comparable in magnitude to single-round improvements, overly strict or overly permissive acceptance rules can alike distort the evolutionary trajectory. Consequently, judges and diagnostic feedback must go beyond post-hoc scoring: they should compare proxy and generated videos to faithfully capture both the costs and benefits of production decisions, and balance safeguards against regression with room 
for incremental progress during cross-task program selection. Although truly comprehensive coverage at the level of automated metrics is extremely difficult, if not impossible, to achieve, continually developing judges that are more accurate, broader in coverage, and better aligned with human preferences remains an essential long-term research direction for self-evolving code-video agents.
\section{Conclusion}

In this work, we introduced Reelvolve, a framework for recursively self-evolving code-video agents.
By representing production strategies shared across tasks as evolvable programs, Reelvolve enables agents to conduct autonomous experiments, accumulate knowledge from generation feedback, and jointly refine scene construction and video conditioning at different levels of granularity.
We further introduced CVRSI-Bench to systematically evaluate recursive self-improvement in code-video agents.
Experiments across two video foundation models demonstrate that Reelvolve improves both spatiotemporal control and video quality while keeping all foundation model parameters fixed.
Our findings suggest that code can serve as a medium for expressing creative intent, as an experimental tool for probing video generation, and as a carrier of evolvable production strategies, allowing the division of control between code and video models to evolve with experience.

\bibliography{a_cite}
\bibliographystyle{icml2027}

\end{document}